\pdfoutput=1
\documentclass[letterpaper]{article} %
\usepackage{aaai2027}  %
\usepackage[hyphens]{url}  %
\usepackage{graphicx} %
\usepackage{natbib}  %
\usepackage{caption} %
\usepackage{amsmath}
\usepackage{amssymb}  %
\usepackage{bm}       %
\usepackage{colortbl} %
\usepackage{multirow}
\usepackage[capitalise,noabbrev]{cleveref} %

\usepackage{booktabs}
\definecolor{gainred}{RGB}{192,0,0} %
\newcommand{\Fset}{\mathrm{F}}
\newcommand{\Rset}{\mathrm{R}}
\newcommand{\Uset}{\mathrm{U}}

\title{Group-Splat: Ray-Consistently Quantized Gaussian Features for 3D Scene Segmentation}
\author{
    Gilhan Park\textsuperscript{\rm 1},
    Tae-Young Kim\textsuperscript{\rm 1},
    SuBeen Lee\textsuperscript{\rm 2}\thanks{This work was initiated at Sungkyunkwan University and completed at AI Lab, CTO Division, LG Electronics.},
    Sanghoon Han\textsuperscript{\rm 1},
    Jae-Pil Heo\textsuperscript{\rm 1}\corresponding
}
\affiliations{
    \textsuperscript{\rm 1}Sungkyunkwan University, Suwon, South Korea\\
    \textsuperscript{\rm 2}AI Lab, CTO Division, LG Electronics, South Korea
}

\begin{document}

\maketitle

\begin{abstract}
\looseness=-1 3D scene segmentation aims to assign consistent instance labels to each element of a 3D representation, enabling applications like scene editing. Recent approaches built on 3D Gaussian Splatting (3DGS) achieve this by augmenting each Gaussian with a learnable feature vector.
Since obtaining consistent instance annotations across multiple views is costly, these approaches commonly rely on 2D pseudo-labels from zero-shot tracking models to supervise Gaussian features and lift 2D instance identities into 3D representations.
However, these pseudo-labels are not guaranteed to be consistent across views: the same object can be assigned different instance IDs, particularly at occlusions and viewpoint transitions.
Under conflicting supervision, Gaussian features struggle to converge to a single instance representation.
Moreover, $\alpha$-blending poses a challenge at the pixel level: when different Gaussian features are blended along a ray, the weighted aggregation produces less discriminative pixel representations.
To address these issues, we propose \textit{Group-Splat}, which quantizes each Gaussian feature vector to its nearest prototype in a learnable codebook, with an orthogonality constraint to preserve discriminative power, forcing every Gaussian to commit to a single group rather than converging to intermediate representations.
Moreover, beyond the Gaussian level, we also address pixel feature degradation by encouraging Gaussians along a ray to share the same group, reducing feature mixing during rendering.
Finally, a noise-robust objective stabilizes training against imperfect pseudo-labels.
Our experiments demonstrate that Group-Splat achieves state-of-the-art performance through its robustness to noisy pseudo-label supervision.
\end{abstract}
\section{Introduction}
\label{sec:introduction}
3D scene segmentation has gained increasing attention as a core capability for scene editing, robotics, and autonomous driving~\cite{PointNet, DrivingGaussian, Feature3DGS, Splatam, VRGS}. In particular, 3D Gaussian Splatting~(3DGS)~\cite{3DGS}, which enables real-time rendering and high-quality novel-view synthesis, has become a preferred representation for instance-level 3D segmentation~\cite{GaussianGrouping, Gaga, Feature3DGS, UnifiedLift}.
These 3DGS-based methods augment each Gaussian primitive with a learnable feature vector, which serves as Gaussian features. The Gaussian features are then accumulated along each ray via $\alpha$-blending to produce per-pixel features, which are decoded into instance predictions.
Training %
\begin{figure}[t!]
    \centering
    \includegraphics[width=0.97\linewidth]{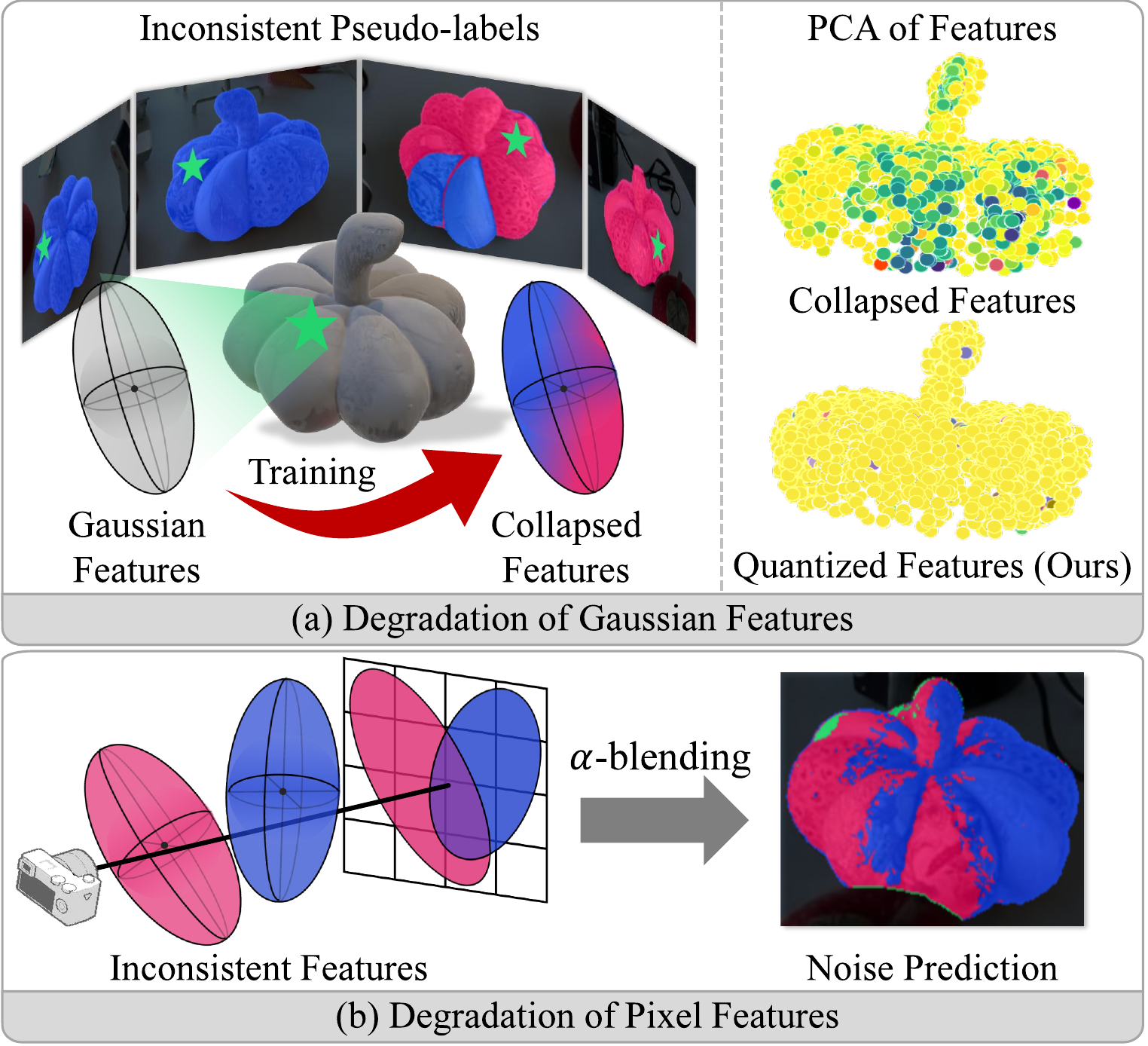}
    \caption{
    Feature degradation under noisy supervision and $\alpha$-blending.
    (a)~When 2D tracking models assign inconsistent instance IDs to the same object across views, continuous Gaussian features receive conflicting supervision and drift toward an averaged representation, losing discriminative power. PCA visualization shows that collapsed features (non-yellow) become entangled with the target object (yellow), whereas our quantized features maintain clear separation.
    (b)~When Gaussians from the same object carry different features due to conflicting supervision, $\alpha$-blending aggregates them along a ray and produces noisy pixel features, leading to degraded predictions. When Gaussians share consistent features, the rendered pixel-level features remain discriminative and yield precise predictions.
    }
    \label{fig:fig_1}
\end{figure}%
these Gaussian features relies on consistent 2D segmentation masks across multiple views. Since manually annotating such masks for all viewpoints is costly, existing methods commonly extract 2D pseudo-labels from zero-shot tracking models~\cite{DEVA, SAM2}.

However, such trackers are optimized for temporal consistency within a video sequence and lack explicit 3D priors such as camera poses or geometry; even with strong trackers, the same object can thus be assigned different instance IDs at occlusions and viewpoint transitions. Once lifted across posed views, these residual ID switches accumulate into substantially noisy 3D supervision.
Since each Gaussian primitive is observed from multiple viewpoints, these inconsistent IDs impose conflicting supervision: as illustrated in~\cref{fig:fig_1}~(a), each continuous feature vector collapses toward the mean of the conflicting signals to minimize the overall loss, entangling distinct instance identities and losing discriminative power.
In addition, the $\alpha$-blending mechanism~\cite{3DGS,LangSplat} accumulates multiple Gaussian features along a ray, mixing different features into a single pixel representation and making the rendered pixel features less discriminative, as shown in~\cref{fig:fig_1}~(b).
Under noisy pseudo-label supervision, these two aspects of degradation jointly undermine the quality of the final segmentation.

To overcome these limitations, we propose \textit{\textbf{Group-Splat}}, a framework that enforces discrete features at the Gaussian level and object-consistent representations at the pixel level for robust 3D segmentation under noisy pseudo-labels.
We introduce vector quantization of Gaussian features with an orthogonality-regularized codebook that maps each feature vector to its nearest discrete prototype.
Through quantization, features are prevented from converging to ambiguous intermediate values under conflicting supervision, as illustrated in~\cref{fig:fig_1}~(a), and orthogonality regularization applied to the codebook prototypes encourages them to be mutually separated, so that each group occupies a distinct direction.

However, even after assigning discrete prototypes to each Gaussian, the rendered pixel features can still be ambiguous when $\alpha$-blending aggregates prototypes from different groups along a ray.
To address this, we propose a ray consistency loss that encourages all Gaussians along a ray to belong to the same group.
This loss leverages the following property: when unit-norm prototypes from the same group are blended, the norm of the rendered pixel features equals the accumulated opacity, but decreases when prototypes from different groups are mixed.

\looseness=-1 Finally, to mitigate the adverse effect of noise in pseudo-labels generated by a 2D tracker, we adopt the symmetric cross-entropy loss~\cite{SCE}, which naturally suppresses gradients from incorrect instance IDs and enables stable training.

To summarize, our main contributions are as follows:
\begin{enumerate}
    \item We propose Group-Splat, which quantizes each Gaussian feature vector to a discrete prototype in a learnable codebook, preventing feature collapse under conflicting multi-view supervision. An orthogonality constraint further ensures that prototypes remain well-separated in the feature space.
    \item We enforce Gaussians along a ray to share the same group identity to avoid ambiguous pixel features during rendering, alongside a noise-robust objective to stabilize training against imperfect 2D supervision.
    \item Experiments on open-vocabulary and class-agnostic segmentation benchmarks demonstrate that Group-Splat achieves state-of-the-art performance while maintaining robustness under noisy pseudo-label supervision.
\end{enumerate}
\section{Related Work}
\label{sec:related_work}

\subsection{Neural 3D Scene Representation}
3D Gaussian Splatting~(3DGS)~\cite{3DGS} replaces the costly volume rendering of NeRF~\cite{nerf} with point-based primitives and tile-based rasterization, achieving high-quality reconstruction at real-time rates. Subsequent works improve its representation capability and efficiency~\cite{3DGS-MCMC, MiniSplatting, MipSplatting, Taming3DGS} and extend it to dynamic scene modeling~\cite{4DGS, Deformable3DGS}, 3D scene editing~\cite{GaussCtrl, GaussianEditor, GaussianGrouping}, and scene understanding~\cite{LangSplat, LEGaussians, OpenGaussian, Fmgs}.

\begin{figure*}[t!]
    \centering
    \includegraphics[width=0.94\textwidth]{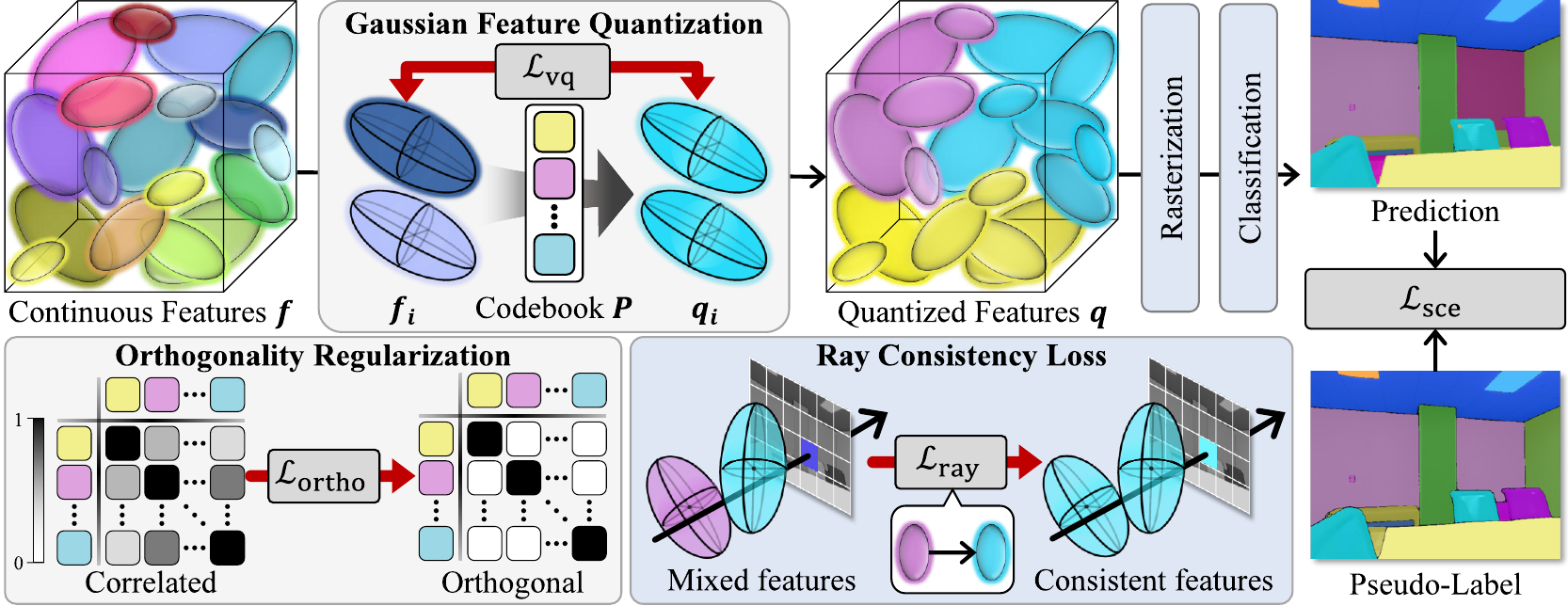}
    \caption{
    Overview of the Group-Splat pipeline.
    Gaussian features $\bm{f}$ are quantized to codebook prototypes $\bm{q}$ via the quantization loss $\mathcal{L}_{\text{vq}}$ with orthogonality regularization $\mathcal{L}_{\text{ortho}}$; the ray consistency loss $\mathcal{L}_{\text{ray}}$ keeps the $\alpha$-blended pixel features group-consistent during rasterization; and the noise-robust objective $\mathcal{L}_{\text{sce}}$ supervises the rendered features with 2D pseudo-labels.
    }
    \label{fig:fig_2}
\end{figure*}
\subsection{Lifting 2D Foundation Models to 3D}
Since 2D vision foundation models~\cite{CLIP,DINO,SAM} produce view-dependent instance predictions, prior works enforce cross-view consistency when lifting their knowledge into 3D~\cite{Semantic-NeRF, ContrastiveLift}: Panoptic Lifting~\cite{PanopticLifting} replaces inconsistent 2D instance IDs with surrogate IDs for multi-view-consistent understanding. In parallel, LERF~\cite{LERF} extends feature-field distillation~\cite{DFF} to CLIP embeddings for text-conditioned 3D relevancy maps.
To avoid the volume-rendering bottleneck of these NeRF-based methods, recent works instead augment 3DGS with learnable per-Gaussian instance features~\cite{SAGA, GARField, OmniSeg3D, EgoLifter, CoSSegGaussians}.
LangSplat~\cite{LangSplat} assigns language features derived from SAM~\cite{SAM} and CLIP~\cite{CLIP} to each Gaussian for open-vocabulary understanding.
Unified-Lift~\cite{UnifiedLift} learns continuous Gaussian features via a contrastive loss and associates them with a learnable object-level codebook through area-aware bipartite matching for end-to-end prediction without clustering; its codebook, however, acts as a classification head over the rendered features, leaving the per-Gaussian features themselves continuous.
Most related to ours, ObjectGS~\cite{ObjectGS} assigns a fixed one-hot ID to the Scaffold-GS anchors~\cite{ScffoldGS} of each object, replacing continuous feature optimization with a classification loss to avoid semantic ambiguity during $\alpha$-blending; however, it does not address degradation under noisy pseudo-labels.
In contrast, we quantize the Gaussian features themselves into learnable prototypes with orthogonality regularization, providing robustness to conflicting multi-view supervision.
\section{Method}
\label{sec:method}
\subsection{Preliminaries and Challenge}
\label{subsec: Preliminaries and challenge}
\subsubsection{Preliminaries.}
\label{subsec:Preliminaries}

3D Gaussian Splatting~(3DGS)~\cite{3DGS} represents a scene as a set of 3D Gaussians~$\mathcal{G} = \{G_i\}_{i=1}^{N}$, each defined by learnable center position~$\bm{\mu}_i \in \mathbb{R}^3$, scale~$\bm{s}_i \in \mathbb{R}^3$, rotation~$\bm{r}_i \in \mathbb{R}^4$, opacity~$o_i \in \mathbb{R}$, and color~$\bm{c}_i \in \mathbb{R}^3$ represented by Spherical Harmonics.
To render a view, each Gaussian is projected~(i.e., splatted) into 2D screen space, yielding a 2D Gaussian $G_i'(\bm{u})$, where $\bm{u} \in \mathcal{U}$ denotes the pixel coordinate and $\mathcal{U}$ the set of all pixels in the rendered image.
For instance-level segmentation, each Gaussian is additionally assigned a learnable feature vector $\bm{f}_i \in \mathbb{R}^d$, and the per-pixel features $\bm{F}(\bm{u}) \in \mathbb{R}^d$ are rendered via depth-ordered front-to-back $\alpha$-blending:
\begin{gather}
    \label{eq2}
    \bm{F}(\bm{u}) = \sum_{i \in \mathcal{N}_{\bm{u}}} \bm{f}_i \, \alpha_i
    \prod_{j=1}^{i-1}(1 - \alpha_j), \quad
    \alpha_i = o_i \, G_i'(\bm{u}),
\end{gather}
where $\mathcal{N}_{\bm{u}}$ is the depth-ordered sequence of Gaussians projecting onto pixel $\bm{u}$ and $\alpha_i \in [0,1]$ is the blending weight of the $i$-th projected Gaussian, given by its opacity $o_i$ weighted by the projected Gaussian $G_i'(\bm{u})$; the pixel color $\bm{C}(\bm{u})$ is blended from $\bm{c}_i$ in the same manner.
The rendered features are decoded (e.g., via a linear classifier or clustering) into per-pixel predictions, supervised by cross-entropy against 2D instance labels. Since consistent annotations for all views are costly, existing methods instead use 2D pseudo-labels, commonly obtained from SAM-based zero-shot trackers~\cite{DEVA, SAM2} or by aligning per-frame SAM~\cite{SAM} masks across views via linear assignment~\cite{UnifiedLift}.

\subsubsection{Challenge.}
\label{subsec:challenge}
While 2D tracking models are trained to produce temporally consistent labels within a video sequence, they lack explicit 3D priors; hence the pseudo-labels can still assign different instance IDs to the same object across views, particularly at occlusions and viewpoint transitions.
Each Gaussian feature vector $\bm{f}_i$ then receives conflicting supervision and drifts toward the mean of these contradictory signals, entangling distinct instance information and losing discriminative power.
Beyond the Gaussian level, when Gaussians belonging to the same object converge to different features under inconsistent supervision, the $\alpha$-blending in~\cref{eq2} aggregates them into a single pixel representation, making the rendered pixel features less discriminative. These two problems jointly degrade the discriminability of both $\bm{f}_i$ and $\bm{F}(\bm{u})$, making robust 3D scene segmentation under noisy pseudo-labels challenging.

\subsection{Overview}
\label{subsec:overview}
To address these challenges, we propose \textbf{Group-Splat}, which assigns each Gaussian a distinct, view-consistent instance identity through three complementary components, as illustrated in~\cref{fig:fig_2}.
First, to ensure that each Gaussian feature vector $\bm{f}_i$ commits to a single group despite instance IDs varying across views, we introduce vector quantization of Gaussian features with orthogonality regularization. By quantizing each $\bm{f}_i$ to the nearest prototype in a learnable codebook of $K$ discrete states, the feature is constrained to select one group rather than averaging over conflicting supervision signals.
Second, we propose a ray consistency loss to mitigate the feature mixing caused by $\alpha$-blending. By encouraging Gaussians along the same ray to share a consistent group assignment, this loss helps produce object-consistent pixel features.
Finally, a Noise-Robust Optimization strategy reduces the influence of incorrect pseudo-labels and stabilizes training under noisy supervision.

\subsection{Gaussian Feature Quantization with Orthogonality}
\label{subsec:vq}
Since a continuous feature vector $\bm{f}_i$ can converge to any point between conflicting supervision targets, we introduce Gaussian feature quantization, inspired by vector quantization~\cite{VQVAE}, which restricts each $\bm{f}_i$ to one of $K$ discrete prototypes, forcing a hard assignment to a single group.
Concretely, we define a learnable codebook $\bm{P} = [\bm{p}_1, \ldots, \bm{p}_K]^\top \in \mathbb{R}^{K \times d}$, where each row is a learnable prototype representing a group.
Given a Gaussian feature vector $\bm{f}_i$, we assign it to the nearest prototype in terms of $\ell_2$ distance:
\begin{gather}
    \label{eq3}
    k_i = \mathop{\mathrm{argmin}}_{j \in \{1,\ldots,K\}} \|\bm{f}_i - \bm{p}_j\|_2^2.
\end{gather}
The assigned prototype $\bm{p}_{k_i}$ becomes the quantized feature $\bm{q}_i$.
Since the $\mathrm{argmin}$ operation is non-differentiable, we apply the straight-through estimator~\cite{VQVAE}: $\bm{q}_i = \bm{f}_i + \mathrm{sg}(\bm{p}_{k_i} - \bm{f}_i)$, where $\mathrm{sg}(\cdot)$ is the stop-gradient operator.
During rendering, $\bm{q}_i$ replaces $\bm{f}_i$ to produce the quantized pixel features $\bm{Q}(\bm{u})$:
\begin{gather}
\label{eq4}
    \bm{Q}(\bm{u}) = \sum_{i \in \mathcal{N}_{\bm{u}}} \bm{q}_i \, \alpha_i \prod_{j=1}^{i-1}(1 - \alpha_j).
\end{gather}
Unlike $\bm{F}(\bm{u})$ in~\cref{eq2}, which aggregates continuous features, $\bm{Q}(\bm{u})$ is composed entirely of discrete prototypes. This discretization ensures that each Gaussian feature vector commits to a single group rather than averaging over conflicting signals.
The codebook and Gaussian features are jointly trained with a quantization loss~\cite{VQVAE, STE} that aligns each feature vector and its assigned prototype:
\begin{align}
    \label{eq5}
    \mathcal{L}_{\text{vq}} = \frac{1}{N}
    \sum_{i=1}^{N} \Big(
    &\|\bm{p}_{k_i} - \mathrm{sg}(\bm{f}_i)\|_2^2 \notag\\
    &+ \beta\,\|\mathrm{sg}(\bm{p}_{k_i}) - \bm{f}_i\|_2^2 \Big),
\end{align}
where $N$ is the number of Gaussians and $\beta$ is the commitment cost.
$\mathcal{L}_{\text{vq}}$ encourages each $\bm{f}_i$ to stay close to its assigned prototype $\bm{p}_{k_i}$.
However, if prototypes occupy similar directions in the feature space, Gaussians from distinct groups may be assigned to the same prototype.
To prevent this, we penalize prototype pairs whose cosine similarity exceeds a threshold $\tau$:
\begin{gather}
    \label{eq6}
    \mathcal{L}_{\text{ortho}} = \frac{1}{K(K-1)} \sum_{m=1}^{K} \sum_{\substack{n=1 \\ n \neq m}}^{K}
    \max\!\bigl(0,\,
    \langle \bm{p}_m, \bm{p}_n \rangle
    - \tau\bigr),
\end{gather}
where $\langle \cdot, \cdot \rangle$ is the cosine similarity between prototypes $\bm{p}_m$ and $\bm{p}_n$.
Together, discrete quantization and orthogonality regularization construct a discriminative feature space, encouraging distinct groups to remain separable and robust against noisy multi-view supervision.

\subsection{Ray Consistency Loss}
\label{subsec:ray}
Although Gaussian feature quantization assigns each Gaussian a discrete prototype, the rendering process in~\cref{eq4} relies on $\alpha$-blending, which inevitably mixes quantized features from different groups and produces ambiguous pixel features.
To address this, we leverage a norm-based property of the unit-norm prototypes and design a loss that penalizes inconsistent feature aggregation along a ray.
Specifically, we normalize the quantized features as $\bar{\bm{q}}_i = \bm{q}_i / \|\bm{q}_i\|_2$ and render them along a ray at pixel $\bm{u}$:
\begin{gather}
    \bar{\bm{Q}}(\bm{u}) = \sum_{i \in \mathcal{N}_{\bm{u}}} \bar{\bm{q}}_i \, \alpha_i \prod_{j=1}^{i-1}(1 - \alpha_j).
\end{gather}
Let $A(\bm{u}) = \sum_{i \in \mathcal{N}_{\bm{u}}} \alpha_i \prod_{j=1}^{i-1}(1 - \alpha_j)$ denote the accumulated opacity at pixel $\bm{u}$.
If all quantized features along the ray belong to the same group, every $\bar{\bm{q}}_i$ is identical, so $\|\bar{\bm{Q}}(\bm{u})\|_2 = A(\bm{u})$.
When quantized features from different groups are blended, the resulting norm decreases: $\|\bar{\bm{Q}}(\bm{u})\|_2 < A(\bm{u})$.
The ratio $\|\bar{\bm{Q}}(\bm{u})\|_2 / A(\bm{u})$ therefore measures group consistency along the ray, reaching unity only when all quantized features share the same group.
Based on this observation, we define the ray consistency loss $\mathcal{L}_{\text{ray}}$ as:
\begin{gather}
    \label{eq8}
    \mathcal{L}_{\text{ray}} = \frac{1}{|\mathcal{U}|}
    \sum_{\bm{u} \in \mathcal{U}}
    \left(
    \frac{\|\bar{\bm{Q}}(\bm{u})\|_2}{A(\bm{u})+\epsilon}
    - 1
    \right)^2,
\end{gather}
where $\epsilon$ is a small constant for numerical stability.
By applying this pixel-wise penalty, $\mathcal{L}_{\text{ray}}$ encourages all quantized features along a ray to share the same group, producing object-consistent pixel features $\bm{Q}(\bm{u})$.
\subsection{Noise-Robust Optimization}
\label{subsec:rce}
Despite the constraints introduced in the two preceding subsections, optimization under noisy supervision can still become unstable when using the cross-entropy~(CE) loss, since CE treats all labels as equally reliable and may produce large gradients even for incorrect labels. To address this, we adopt the symmetric cross-entropy~(SCE) loss~\cite{SCE}, which combines the standard CE with a reverse cross-entropy~(RCE) term that naturally down-weights noisy labels.
To apply SCE, we use the codebook prototypes as a linear classifier.
For each pixel $\bm{u}$, a logit vector $\bm{z}(\bm{u}) \in \mathbb{R}^K$ is obtained by projecting the rendered pixel features onto each prototype, $z_m(\bm{u}) = \bm{p}_m^\top \bm{Q}(\bm{u})$ for $m = 1, \ldots, K$, and supervised with the pixel-wise SCE loss~\cite{SCE}. Let $\hat{\bm{y}}(\bm{u}) = \mathrm{softmax}(\bm{z}(\bm{u}))$ denote the predicted probability and $\bm{y}(\bm{u})$ the one-hot pseudo-label:
\begin{gather}
    \label{eq10}
    \mathcal{L}_{\text{sce}} = \frac{1}{|\mathcal{U}|} \sum_{\bm{u} \in \mathcal{U}} \left( \lambda_{\text{ce}} \, \ell_{\text{ce}}(\bm{u}) + \lambda_{\text{rce}} \, \ell_{\text{rce}}(\bm{u}) \right),
\end{gather}
where $\ell_{\text{ce}}(\bm{u}) = - \sum_{m=1}^{K} y_m(\bm{u}) \log \hat{y}_m(\bm{u})$ is the standard CE, $\ell_{\text{rce}}(\bm{u}) = - \sum_{m=1}^{K} \hat{y}_m(\bm{u}) \log \max\{y_m(\bm{u}), \epsilon\}$ is the reverse cross-entropy~(RCE), and $\lambda_{\text{ce}}$, $\lambda_{\text{rce}}$ are balancing weights.
When the pseudo-label is incorrect, $\hat{\bm{y}}(\bm{u})$ assigns low probability to the labeled class, naturally suppressing the RCE gradient and stabilizing training without explicit noise estimation.

\begin{table*}[t!]
\setlength{\tabcolsep}{10.0pt} %
\centering
\small
\begin{tabular}{l|cc|cc|cc|cc}
    \toprule
    \multirow{2}{*}{Model}
    & \multicolumn{2}{c|}{figurines}
    & \multicolumn{2}{c|}{ramen}
    & \multicolumn{2}{c|}{teatime}
    & \multicolumn{2}{c}{Average} \\
    & mIoU & mBIoU & mIoU & mBIoU & mIoU & mBIoU & mIoU & mBIoU \\
    \midrule
    LERF$^\dagger$~\cite{LERF}                & 33.5 & 30.6 & 28.3 & 14.7 & 49.7 & 42.6 & 37.2 & 29.3 \\
    LangSplat$^\dagger$~\cite{LangSplat}           & 52.8 & 50.5 & 50.4 & 44.7 & 69.5 & 65.6 & 57.6 & 53.6 \\
    DEVA$^\dagger$~\cite{DEVA}                & 46.2 & 45.1 & 56.8 & 51.1 & 54.3 & 52.2 & 52.4 & 49.5 \\
    SA3D$^\dagger$~\cite{SA3D}                & 24.9 & 23.8 & 7.4  & 7.0  & 42.5 & 39.2 & 24.9 & 23.3 \\
    GSG$^\dagger$~\cite{GaussianGrouping}         & 69.7 & 67.9 & 77.0 & 68.7 & 71.7 & 66.1 & 72.8 & 67.6 \\
    Gaga$^\dagger$~\cite{Gaga}                & 92.3 & \textbf{90.8} & 72.0 & 63.3 & 71.2 & 68.4 & 78.5 & 74.2 \\
    Unified-Lift~\cite{UnifiedLift}                  & 88.2 & 86.6 & 76.3 & 69.8 & 78.0 & 75.7 & 80.8 & 77.4 \\
    ObjectGS~\cite{ObjectGS}                      & 88.2 & 85.2 & 88.0 & 79.9 & 88.9 & \textbf{88.6} & 88.4 & 84.6 \\
    \rowcolor{red!10}
    Ours
    & \textbf{92.6} & 90.3
    & \textbf{89.5} & \textbf{84.6}
    & \textbf{90.1} & \textbf{88.6}
    & \textbf{90.8} & \textbf{87.8} \\
    \bottomrule
\end{tabular}
\normalsize
\caption{Open-vocabulary segmentation results on the LERF-Mask dataset~\cite{LERF}. We follow the evaluation protocol of GSG~\cite{GaussianGrouping}. $\dagger$ indicates results taken from~\cite{GaussianGrouping, ObjectGS}.}
\label{table:lerfmask}
\end{table*}
\begin{table*}[t]
\setlength{\tabcolsep}{8.0pt} %
\renewcommand{\arraystretch}{1.1}
\centering
\small
\begin{tabular}{l|l l|c c c c|c c c}
    \toprule
    Dataset & Mask & Model & IoU & Acc & Precision & Recall & PSNR & SSIM & LPIPS \\
    \midrule
    \multirow{4}{*}{Replica}
    & \multirow{2}{*}{SAM2} & GSG~\cite{GaussianGrouping} & 36.56 & 66.48 & 20.12 & 36.45 & 39.10 & 0.978 & 0.038 \\
    & & \cellcolor{red!10}Ours & \cellcolor{red!10}\textbf{38.40} & \cellcolor{red!10}\textbf{67.89} & \cellcolor{red!10}\textbf{40.42} & \cellcolor{red!10}\textbf{41.47} & \cellcolor{red!10}39.81 & \cellcolor{red!10}0.980 & \cellcolor{red!10}0.038 \\
    \cline{2-10}
    & \multirow{2}{*}{MA} & GaGa~\cite{Gaga} & 46.26 & 72.47 & 39.34 & 52.67 & 39.73 & 0.978 & 0.036 \\
    & & \cellcolor{red!10}Ours & \cellcolor{red!10}\textbf{50.45} & \cellcolor{red!10}\textbf{74.47} & \cellcolor{red!10}\textbf{56.46} & \cellcolor{red!10}\textbf{58.02} & \cellcolor{red!10}39.81 & \cellcolor{red!10}0.980 & \cellcolor{red!10}0.038 \\
    \hline
    \multirow{4}{*}{ScanNet$++$}
    & \multirow{2}{*}{SAM2} & GSG~\cite{GaussianGrouping} & 57.91 & 81.40 & 27.68 & 64.94 & 29.51 & 0.884 & 0.309 \\
    & & \cellcolor{red!10}Ours & \cellcolor{red!10}\textbf{59.64} & \cellcolor{red!10}\textbf{82.94} & \cellcolor{red!10}\textbf{43.80} & \cellcolor{red!10}\textbf{68.09} & \cellcolor{red!10}29.66 & \cellcolor{red!10}0.901 & \cellcolor{red!10}0.329 \\
    \cline{2-10}
    & \multirow{2}{*}{MA} & GaGa~\cite{Gaga} & 45.10 & 55.57 & 21.55 & 50.45 & 30.27 & 0.906 & 0.311 \\
    & & \cellcolor{red!10}Ours & \cellcolor{red!10}\textbf{45.83} & \cellcolor{red!10}\textbf{55.64} & \cellcolor{red!10}\textbf{27.43} & \cellcolor{red!10}\textbf{50.83} & \cellcolor{red!10}29.95 & \cellcolor{red!10}0.907 & \cellcolor{red!10}0.318 \\
    \bottomrule
\end{tabular}
\normalsize
\caption{Class-agnostic instance-level segmentation on Replica~\cite{replica} and ScanNet$++$~\cite{scannet++}.}
\label{table:panoptic}
\end{table*}
\subsection{Training Objective}
We incorporate the quantization loss $\mathcal{L}_{\text{vq}}$~(\cref{eq5}) and the orthogonality regularizer $\mathcal{L}_{\text{ortho}}$~(\cref{eq6}), together with the ray consistency loss $\mathcal{L}_{\text{ray}}$~(\cref{eq8}). For supervision, we adopt the symmetric cross-entropy loss $\mathcal{L}_{\text{sce}}$ in place of the standard cross-entropy loss. Following 3DGS~\cite{3DGS}, we use $\mathcal{L}_{1}$ and $\mathcal{L}_{\text{SSIM}}$~\cite{SSIM} as photometric losses.
Our overall training loss $\mathcal{L}$ can be expressed as:
\begin{align}
    \mathcal{L} ={}& \underbrace{(1-\lambda_{\text{SSIM}})\mathcal{L}_{1} + \lambda_{\text{SSIM}}\mathcal{L}_{\text{SSIM}}}_{\text{Photometric loss}} \notag\\
    &+ \underbrace{\mathcal{L}_{\text{vq}} + \lambda_{\text{ortho}}\mathcal{L}_{\text{ortho}} + \lambda_{\text{ray}}\mathcal{L}_{\text{ray}} + \mathcal{L}_{\text{sce}}}_{\text{Our objectives}},
\end{align}
where $\lambda_{\text{SSIM}}$, $\lambda_{\text{ortho}}$, and $\lambda_{\text{ray}}$ are hyperparameters that control the weights of the photometric, orthogonality, and ray consistency loss terms, respectively.
\section{Experiments}
\label{sec:experiments}
\subsection{Dataset and Experimental Protocols}
\label{subsec:setting}
\subsubsection{Datasets.}
We conduct experiments on three datasets across two tasks: open-vocabulary segmentation and class-agnostic instance-level segmentation.
\looseness=-1 For open-vocabulary segmentation~(OVS), we adopt the LERF-Mask dataset~\cite{LERF}, which contains three real-world scenes---\textit{figurines}, \textit{ramen}, and \textit{teatime}---each annotated with six to ten object-level masks and corresponding text queries.
For class-agnostic instance-level segmentation, where the pseudo-labels provide no semantic categories, we use the Replica dataset~\cite{replica} and ScanNet$++$~\cite{scannet++} following \cite{Gaga}.
\subsubsection{Evaluation Protocols.}
For OVS, we adopt Grounding DINO~\cite{groundingdino} to map text queries to predicted mask IDs following~\cite{GaussianGrouping}, and report mIoU and mean Boundary IoU~(mBIoU).
For class-agnostic segmentation, following~\cite{Gaga}, we compute the optimal assignment between predicted and ground-truth segments via the Hungarian algorithm and report IoU, accuracy, precision, and recall with an IoU threshold of $0.5$, along with PSNR, SSIM~\cite{SSIM}, and LPIPS~\cite{LPIPS} for reconstruction quality.
We evaluate under two pseudo-label settings: SAM2~\cite{SAM2} that lifts video-tracked masks from a zero-shot tracking model, and Mask-Association~(MA) that employs the 3D-aware memory bank of~\cite{Gaga} to associate masks across views. \begin{figure*}[t]
    \centering
    \includegraphics[width=0.85\textwidth]{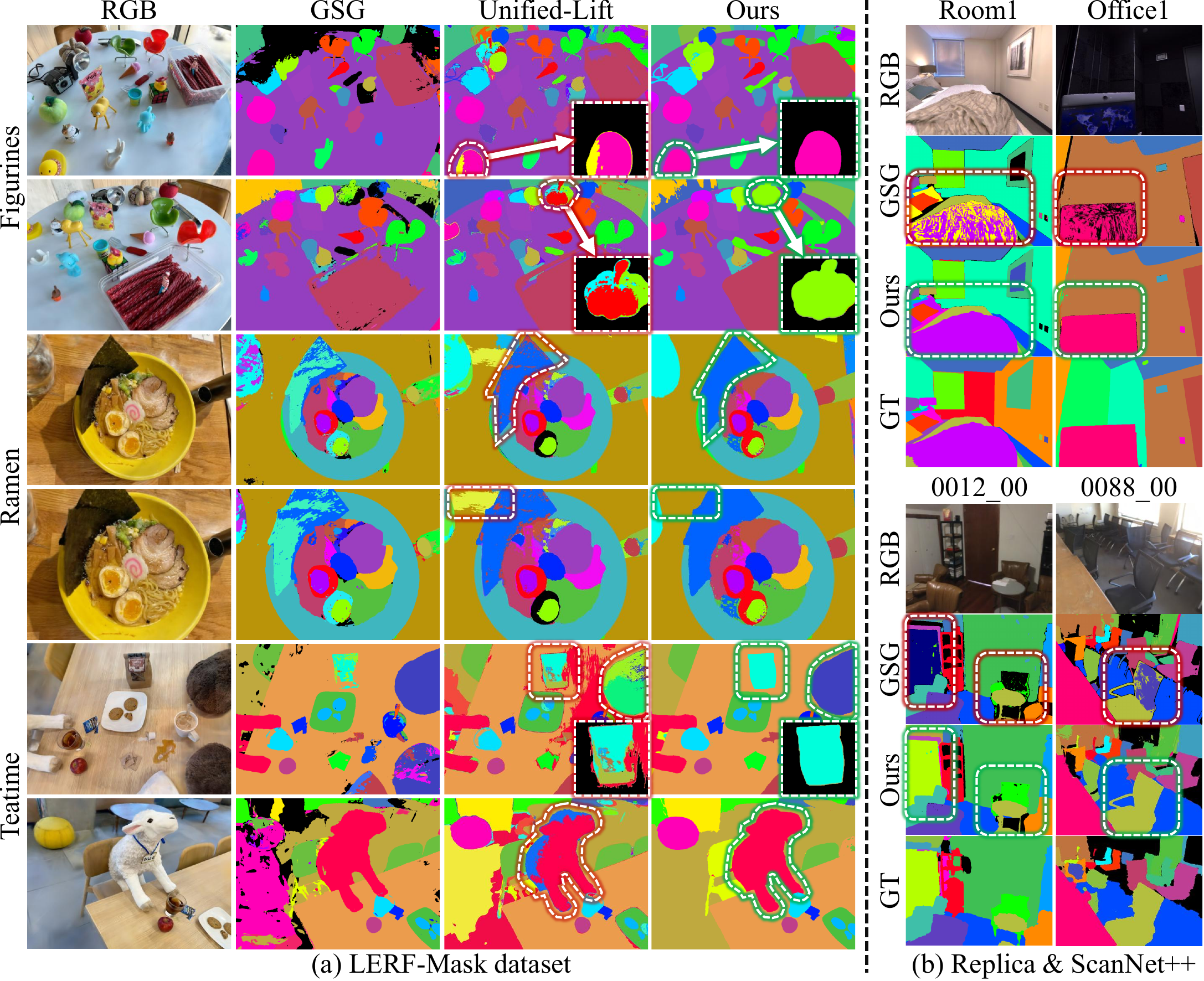}
    \caption{Qualitative segmentation results on (a) LERF-Mask and (b) Replica \& ScanNet$++$. Our method demonstrates stronger robustness to noisy pseudo-labels and more consistent ID assignment across views.}
\label{fig:qualitative}
\end{figure*}
\subsection{Implementation Details}
We build upon the official 3DGS~\cite{3DGS, COLMAP} codebase and jointly optimize all Gaussian parameters, including the proposed feature vectors, for 30,000 iterations on a single NVIDIA 3090 GPU.
Each Gaussian is augmented with a learnable feature vector $\bm{f}_i \in \mathbb{R}^{d}$ with $d{=}16$, rendered through the same splatting pipeline as the RGB attributes.
For Gaussian feature quantization, the codebook consists of $K{=}256$ prototypes of dimension $d$.
We set the commitment cost in $\mathcal{L}_{\text{vq}}$~(\cref{eq5}) to $\beta{=}0.25$ and the cosine-similarity threshold in $\mathcal{L}_{\text{ortho}}$~(\cref{eq6}) to $\tau{=}0.1$.
The loss weights are set to $\lambda_{\text{SSIM}}{=}0.2$, $\lambda_{\text{ortho}}{=}0.1$, and $\lambda_{\text{ray}}{=}1.0$.
For the symmetric cross-entropy loss $\mathcal{L}_{\text{sce}}$, we set $\lambda_{\text{ce}}{=}0.1$ and $\lambda_{\text{rce}}{=}1.0$, following~\cite{SCE}.
\subsection{Comparison with the State of the Art}
\subsubsection{Open-Vocabulary Segmentation.}
We report OVS results on the LERF-Mask dataset in~\cref{table:lerfmask}.
Our method outperforms all existing methods in both average mIoU and mBIoU, while maintaining stable performance across all three scenes.
On the \textit{ramen} scene, which contains densely packed objects with similar appearance, our method yields a notable mBIoU gain, indicating that the discrete prototype representation effectively prevents a single object from being fragmented into multiple segments.
In \cref{fig:qualitative}~(a), existing methods either produce incomplete predictions or assign inconsistent IDs to different parts of the same object.
In contrast, our method produces coherent masks with consistent ID assignment, even in cluttered regions where objects overlap or share similar appearances.

\subsubsection{Class-Agnostic Segmentation.}
\cref{table:panoptic} presents class-agnostic instance-level segmentation results on Replica and ScanNet$++$, evaluated under the SAM2 and MA settings.
Across all settings and datasets, our method achieves notable precision gains over the respective baselines.
This improvement suggests that quantization effectively reduces fragmented predictions where a single object is split into multiple segments due to pseudo-label noise, as observed in \cref{fig:qualitative}~(b).
Furthermore, the rendered image quality~(PSNR and LPIPS) remains comparable to the baselines, confirming that our objectives do not compromise rendering fidelity.

\begin{table}[t]
    \centering
    \small
    \setlength{\tabcolsep}{4pt}
    \begin{tabular}{l r@{\hspace{1.5pt}}l r@{\hspace{1.5pt}}l r@{\hspace{1.5pt}}l}
        \toprule
        Method & \multicolumn{2}{c}{mIoU} & \multicolumn{2}{c}{Precision} & \multicolumn{2}{c}{Recall} \\
        \midrule
        Baseline & 57.20 & & 26.26 & & 62.94 & \\
        + VQ w/ $\mathcal{L}_{\text{ortho}}$ & 59.07 & \textcolor{gainred}{+1.87} & 36.15 & \textcolor{gainred}{+9.89} & 66.80 & \textcolor{gainred}{+3.86} \\
        + $\mathcal{L}_{\text{ray}}$ & 59.32 & \textcolor{gainred}{+2.12} & 39.85 & \textcolor{gainred}{+13.59} & 67.32 & \textcolor{gainred}{+4.38} \\
        + $\mathcal{L}_{\text{sce}}$ & \textbf{59.64} & \textcolor{gainred}{+2.44} & \textbf{43.80} & \textcolor{gainred}{+17.54} & \textbf{68.09} & \textcolor{gainred}{+5.15} \\
        \bottomrule
    \end{tabular}
\normalsize
\caption{
    Ablation study on the ScanNet$++$~\cite{scannet++} dataset. Components are added cumulatively; \textcolor{gainred}{red} numbers denote gains over the 3DGS baseline~\cite{3DGS}.
    }
    \label{tab:ablation_scannetpp}
\end{table}
\subsection{Ablation Study}
\subsubsection{Component Analysis.}
We conduct an ablation study on the ScanNet$++$~\cite{scannet++} dataset using SAM2~\cite{SAM2} pseudo-labels to verify the contribution of each component, as summarized in~\cref{tab:ablation_scannetpp}.
The baseline augments vanilla 3DGS~\cite{3DGS} with continuous Gaussian features and supervises them with the standard cross-entropy loss.
Introducing vector quantization~(VQ) of Gaussian features with orthogonality regularization yields a notable precision gain, demonstrating that quantization effectively reduces ambiguous predictions caused by conflicting multi-view supervision.
Adding the ray consistency loss further increases precision, confirming that enforcing group-consistent $\alpha$-blending suppresses feature mixing at the pixel level.
Applying the noise-robust objective yields the best overall performance across all metrics.
Each component addresses a complementary source of degradation: Gaussian feature ambiguity, pixel feature mixing, and noisy pseudo-labels, respectively.
\subsubsection{Gaussian Feature Analysis.}
\begin{figure}[t!]
    \centering
    \includegraphics[width=\linewidth]{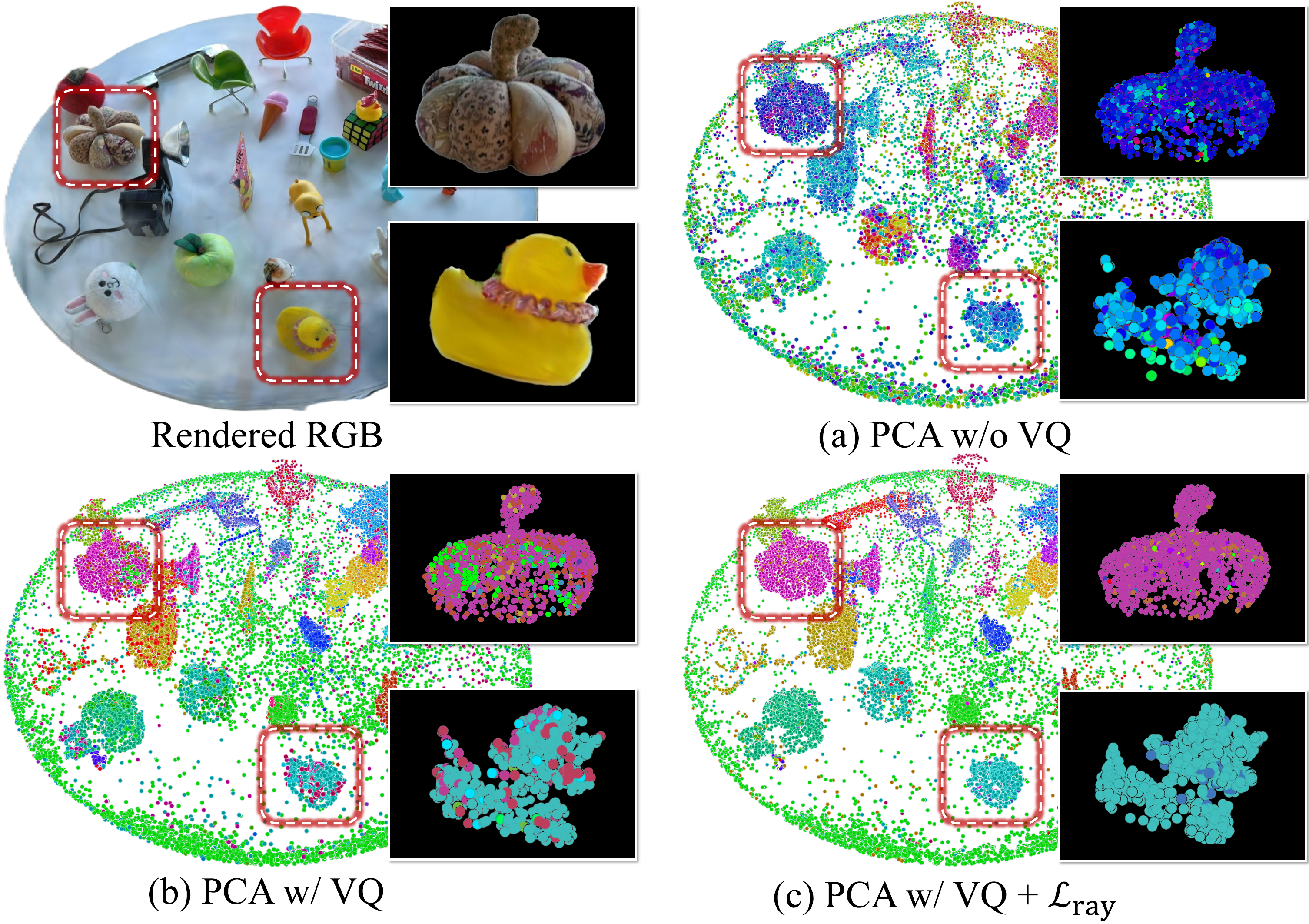}
    \caption{Gaussian feature analysis via PCA. (a)~w/o VQ, features collapse to ambiguous intermediate representations and objects appear as inconsistent color mixtures. (b)~w/ VQ, features become more discriminative, yet some objects still mix groups. (c)~w/ VQ and $\mathcal{L}_{\text{ray}}$, each object forms a compact, clearly separated cluster.}
    \label{fig:fig3_v1}
\end{figure}

We analyze how each component of our method improves the discriminability of Gaussian features on the \textit{figurines} scene through PCA visualization and quantitative analysis. Specifically, we compare three settings: (a)~without vector quantization, (b)~with VQ, and (c)~with VQ and $\mathcal{L}_{\text{ray}}$.
As shown in~\cref{fig:fig3_v1}~(a), continuous features collapse to ambiguous intermediate representations, causing Gaussians within each object to appear as an inconsistent mixture of colors in PCA space. In (b), features become more discriminative, but each object still contains some Gaussians that are assigned to different groups. In (c), features of each object form a compact cluster with clear separation between instances.

\begin{table}[t]
\centering
\small
\setlength{\tabcolsep}{4pt}
\begin{tabular}{l cc cc c}
\toprule
\multirow{2}{*}{Method} & \multicolumn{2}{c}{Intra Coh.} & \multicolumn{2}{c}{Inter Disp.} & \multirow{2}{*}{Cos. Sil.} \\
& Avg. & Min. & Avg. & Min. & \\
\midrule
(a) w/o VQ & 0.803 & 0.286 & 0.353 & 0.036 & 0.360 \\
(b) w/ VQ & 0.965 & 0.482 & \textbf{0.440} & 0.052 & 0.835 \\
(c) w/ VQ + $\mathcal{L}_{\text{ray}}$ & \textbf{0.973} & \textbf{0.573} & 0.437 & \textbf{0.071} & \textbf{0.893} \\
\bottomrule
\end{tabular}
\normalsize
\caption{
Gaussian feature analysis on the \textit{figurines} scene. Higher is better for all metrics; formal definitions are provided in \cref{sec:supp:metric}.
}
\label{tab:feature_analysis}
\end{table}
In addition, we quantitatively evaluate the learned Gaussian features with three metrics: Intra Cohesion (pairwise cosine similarity within the same category), Inter Dispersion (the complement of cosine similarity across categories), and Cosine Silhouette (a summary score of whether each feature lies closer to its own category than to any other).
For each pixel, we collect the top-5 Gaussians contributing most to its rendering based on alpha-blending weights and group them by ground-truth category; Avg.\ and Min.\ denote the average and worst case. Formal definitions of these metrics are provided in \cref{sec:supp:metric}.
As shown in \cref{tab:feature_analysis}, (a) exhibits weak cohesion and poor dispersion, as the continuous feature space allows Gaussians to drift without forming clear cluster boundaries. In (b), quantization consolidates Gaussians of the same object into a single prototype, directly improving intra cohesion, while orthogonality regularization pushes prototypes apart and improves inter dispersion. In (c), $\mathcal{L}_\text{ray}$ makes Gaussians along a ray share the same prototype, further tightening cohesion.
Accordingly, the Cosine Silhouette score, which holistically evaluates cluster tightness and separation, rises substantially from (a) to (b) and peaks in (c), confirming that discrete orthogonal prototypes prevent the feature collapse inherent in continuous spaces and that $\mathcal{L}_{\text{ray}}$ resolves the remaining feature mixing along rays.

\subsubsection{Pixel Feature Analysis.}
\begin{figure}[t]
    \centering
    \includegraphics[width=\linewidth]{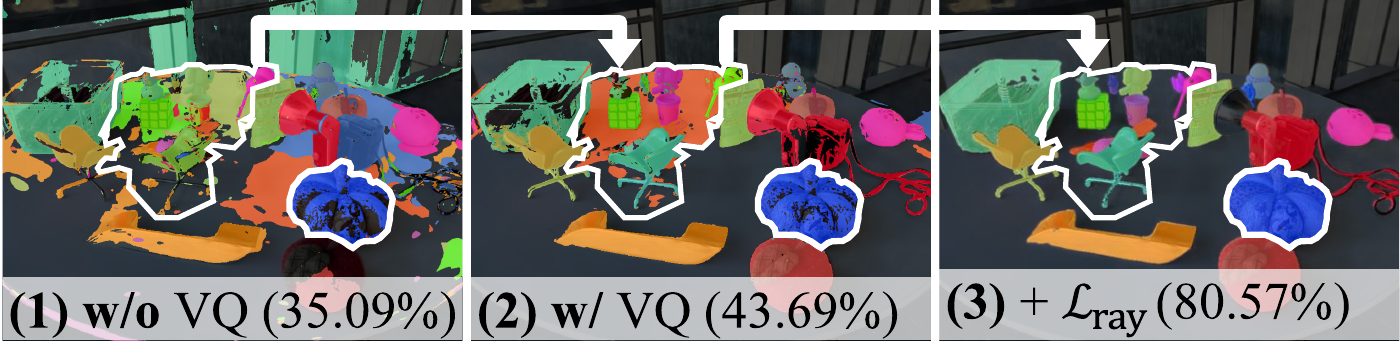}
    \caption{
    Pixel feature analysis. K-means clustering on rendered pixel features for (1)~w/o VQ, (2)~w/ VQ, and (3)~w/ VQ + $\mathcal{L}_{\text{ray}}$, with mIoU scores on LERF-Mask shown in parentheses within each panel.
}
\label{fig:fig_4}
\end{figure}
To directly assess the discriminative quality of the rendered pixel features, we apply K-means clustering to the rendered per-pixel feature maps and evaluate the resulting segments on the LERF-Mask dataset following the same OVS protocol described in the \textit{Evaluation Protocols} paragraph.
As shown in~\cref{fig:fig_4}, setting~(1) fails to capture meaningful object boundaries.
In~(2), discrete prototypes alone improve the clustering quality, confirming that quantization already produces more separable pixel features.
In~(3), the mIoU improves dramatically: the large gap between~(2) and~(3) highlights that, even with discrete Gaussian features, pixel representations are still degraded by feature mixing along rays, making $\mathcal{L}_{\text{ray}}$ critical for producing object-consistent pixel features during $\alpha$-blending.
\section{Conclusion}
\looseness=-1 We propose Group-Splat, a framework for robust 3D segmentation in Gaussian Splatting under noisy pseudo-labels. Vector quantization with orthogonality regularization prevents Gaussian features from averaging over conflicting cross-view supervision, the ray consistency loss keeps rendered pixel features object-consistent under $\alpha$-blending, and the symmetric cross-entropy loss stabilizes training against incorrect pseudo-labels. Group-Splat achieves state-of-the-art performance and, requiring no noise estimation or mask refinement, offers a principled solution for lifting imperfect 2D predictions into a consistent 3D feature field.

\section*{Acknowledgments}
This work was supported in part by MSIT/IITP (No. RS-2020-II201821, RS-2019-II190421, RS-2024-00459618, RS-2024-00437633, RS-2024-00437102, RS-2026-25549037, RS-2025-25442569),  MSIT/NIPA (No. RS-2026-25621569), and KNPA/KIPoT (No. RS-2025-25393280).
Gilhan Park acknowledges support from the Hyundai Motor Chung Mong-Koo Foundation.

\bibliography{aaai2027}

\clearpage
\appendix
\setcounter{figure}{0}
\setcounter{table}{0}
\setcounter{equation}{0}
\renewcommand{\thefigure}{A\arabic{figure}}
\renewcommand{\thetable}{A\arabic{table}}
\renewcommand{\theequation}{A\arabic{equation}}

\section{Overview}
\label{sec:supp:overview}

This appendix provides additional details and results that complement the main paper. \Cref{sec:supp:metric} presents
the formal definitions of the three Gaussian feature analysis metrics, namely Intra Cohesion, Inter Dispersion, and Cosine Silhouette. \Cref{sec:supp:eval} describes the evaluation protocol for class-agnostic instance-level segmentation, including Hungarian matching and the computation of IoU, accuracy, precision, and recall. \Cref{sec:supp:hyperparameter} reports hyperparameter sensitivity analyses on the orthogonality loss weight $\lambda_{\mathrm{ortho}}$, the cosine-similarity threshold $\tau$, and the ray consistency loss weight $\lambda_{\mathrm{ray}}$. \Cref{sec:supp:pseudolabel} analyzes the quality and
error characteristics of the two pseudo-label sources used in our experiments. \Cref{sec:supp:multisurface} examines the behavior of the ray consistency loss when multiple surfaces contribute along the same camera ray. \Cref{sec:supp:application} demonstrates instance-level object removal as a downstream application of Group-Splat. \Cref{sec:supp:qualitative} provides additional qualitative results on Replica and ScanNet++, and \cref{sec:supp:limitation} discusses limitations and future work.

\section{Formal Metric Definitions}
\label{sec:supp:metric}

We provide the formal definitions of the three metrics used in the Gaussian
feature analysis: Intra Cohesion, Inter Dispersion,
and Cosine Silhouette.
All metrics operate on the same underlying feature sets, which we define
below.

Let $\Fset(\bm{u})$ denote the set of top-$5$ Gaussian features with the
highest $\alpha$-blending weight contributions to the rendering of pixel
$\bm{u}$.
Based on this, we define the representative Gaussian feature set
$\Rset(C)$ for a category $C$ as:
\begin{equation}
\Rset(C) = \{ \bm{f}_i \mid \bm{f}_i \in \Fset(\bm{u}),\;
  \text{label}(\bm{u}) = C,\; \bm{u} \in \Uset \},
\end{equation}
where $\text{label}(\bm{u})$ is the ground-truth category of pixel $\bm{u}$
and $\Uset$ is the set of all pixels in the evaluation set.
We denote the normalized cosine similarity as
$\text{sim}(\bm{f}_i, \bm{f}_j) = (\langle \bm{f}_i, \bm{f}_j \rangle + 1) / 2
\in [0, 1]$, where $\langle \cdot, \cdot \rangle$ denotes cosine similarity as defined in \cref{eq6}.

\subsubsection{Intra Cohesion.}
Intra Cohesion measures the consistency of Gaussian features representing the
same category.
We report two variants: $S^\text{intra}_\text{avg}$, the average pairwise
similarity within a category, and $S^\text{intra}_\text{min}$, a worst-case
variant that reflects the most loosely connected feature within each category:
\begin{equation}
\begin{aligned}
S^\text{intra}_\text{avg}(C) &= \frac{1}{|\Rset(C)|\,(|\Rset(C)| - 1)}
  \sum_{\substack{\bm{f}_i, \bm{f}_j \in \Rset(C) \\ j \neq i}}
  \text{sim}(\bm{f}_i, \bm{f}_j), \\
S^\text{intra}_\text{min}(C) &= \frac{1}{|\Rset(C)|}
  \sum_{\bm{f}_i \in \Rset(C)}
  \min_{\substack{\bm{f}_j \in \Rset(C) \\ j \neq i}}
  \text{sim}(\bm{f}_i, \bm{f}_j).
\end{aligned}
\end{equation}
For both variants, higher values indicate tighter within-category clustering.

\subsubsection{Inter Dispersion.}
Inter Dispersion quantifies the degree of separation between Gaussian features
associated with different categories.
$S^\text{inter}_\text{avg}$ measures the average dissimilarity to features
outside the category, while $S^\text{inter}_\text{min}$ captures the
hardest-to-distinguish pair by taking the minimum dissimilarity:
\begin{equation}
\begin{aligned}
S^\text{inter}_\text{avg}(C) &= \frac{1}{|\Rset(C)|\,|\bar{\Rset}(C)|}
  \sum_{\substack{\bm{f}_i \in \Rset(C) \\ \bm{f}_k \in \bar{\Rset}(C)}}
  \bigl(1 - \text{sim}(\bm{f}_i, \bm{f}_k)\bigr), \\
S^\text{inter}_\text{min}(C) &= \frac{1}{|\Rset(C)|}
  \sum_{\bm{f}_i \in \Rset(C)}
  \min_{\bm{f}_k \in \bar{\Rset}(C)}
  \bigl(1 - \text{sim}(\bm{f}_i, \bm{f}_k)\bigr),
\end{aligned}
\end{equation}
where $\bar{\Rset}(C) = \bigcup_{C' \neq C} \Rset(C')$ denotes the set of all
Gaussian features belonging to categories other than $C$.
Higher values indicate better inter-category separation.

\subsubsection{Cosine Silhouette.}
The Cosine Silhouette integrates both cohesion and dispersion into a single
score, measuring whether each Gaussian feature lies closer to its own category
than to any other category in cosine distance space.
Let $a(\bm{f}_i)$ denote the mean cosine distance from $\bm{f}_i$ to other
features in the same category, and $b(\bm{f}_i)$ the mean cosine distance to
the nearest different category:
\begin{equation}
\begin{aligned}
a(\bm{f}_i) &= \frac{1}{|\Rset(C)| - 1}
  \sum_{\substack{\bm{f}_j \in \Rset(C) \\ j \neq i}}
  \bigl(1 - \text{sim}(\bm{f}_i, \bm{f}_j)\bigr), \\
b(\bm{f}_i) &= \min_{C' \neq C} \frac{1}{|\Rset(C')|}
  \sum_{\bm{f}_j \in \Rset(C')}
  \bigl(1 - \text{sim}(\bm{f}_i, \bm{f}_j)\bigr).
\end{aligned}
\end{equation}
The Cosine Silhouette for category $C$ is then defined as:
\begin{equation}
S^\text{sil}(C) = \frac{1}{|\Rset(C)|} \sum_{\bm{f}_i \in \Rset(C)}
  \frac{b(\bm{f}_i) - a(\bm{f}_i)}{\max\bigl(a(\bm{f}_i), b(\bm{f}_i)\bigr)}.
\end{equation}
The score ranges in $[-1, 1]$, where values close to $1$ indicate that
features are well-clustered within their own category and clearly separated
from other categories.

All metrics reported in \cref{tab:feature_analysis} are averaged over all categories.

\section{Class-agnostic Segmentation Metrics}
\label{sec:supp:eval}

We follow GaGa~\cite{Gaga} and evaluate class-agnostic segmentation via optimal
instance matching.
Unlike the standard semantic mIoU (i.e., class-wise pixel IoU averaged over
semantic classes), our metrics treat each instance equally and are computed
after finding the best one-to-one correspondence between predicted and
ground-truth instance IDs.

\subsubsection{IoU Matrix Construction.}
For every pair of a ground-truth instance ID $\ell^{\mathrm{gt}}$ and a
predicted instance ID $\ell^{\mathrm{pred}}$, we compute the binary mask IoU
in each evaluation view, then average only over views where
$\ell^{\mathrm{gt}}$ is visible (i.e., the corresponding ground-truth mask is
non-empty).
This avoids penalizing predictions for instances that are simply out of frame,
yielding a view-averaged IoU score
$\mathrm{IoU}(\ell^{\mathrm{gt}}, \ell^{\mathrm{pred}})$ for each pair.

\subsubsection{Hungarian Matching.}
We apply the Hungarian algorithm to the IoU matrix to find the one-to-one
assignment that maximizes the total IoU.
From this optimal matching we derive four metrics, all reported as
percentages.
\begin{itemize}
    \item \textbf{Mean IoU (IoU).} The average,
      $\mathrm{IoU}(\ell^{\mathrm{gt}}, \ell^{\mathrm{pred}})$ over all
      matched pairs, reflecting the average quality of the best achievable
      correspondences.
    \item \textbf{Pixel Accuracy (Acc).} Per-pixel accuracy after relabeling
      predicted IDs according to the optimal matching.
    \item \textbf{Precision.} The fraction of predicted instances that are
      matched with $\mathrm{IoU}{>}0.5$; extra spurious instances (e.g., from
      over-segmentation) lower this score.
    \item \textbf{Recall.} The fraction of ground-truth instances that are
      matched with $\mathrm{IoU}{>}0.5$; missed instances lower this score.
\end{itemize}

\section{Hyperparameter Sensitivity}
\label{sec:supp:hyperparameter}
\begin{table}[t]
    \centering
    \small
    \setlength{\tabcolsep}{5pt}
    \renewcommand{\arraystretch}{1.1}
    \begin{tabular}{cccccc}
        \toprule
        $\lambda_{\text{ortho}}$ & $\tau$ & IoU & Acc & Precision & Recall \\
        \midrule
        \textbf{0.1} & \textbf{0.1} & \textbf{38.40} & \textbf{67.89} & \textbf{40.42} & \textbf{41.47} \\
        0.25 & 0.1 & 38.38 & 67.90 & 42.27 & 41.65 \\
        0.5  & 0.1 & 38.32 & 67.90 & 43.08 & 42.10 \\
        1.0  & 0.1 & 38.30 & 67.89 & 43.73 & 42.56 \\
        \midrule
        0.1  & 0.0 & 38.20 & 67.72 & 41.43 & 41.79 \\
        0.1  & 0.2 & 38.17 & 67.88 & 39.98 & 40.82 \\
        \bottomrule
    \end{tabular}
    \caption{Sensitivity to $\lambda_{\text{ortho}}$ and $\tau$ on
    Replica~\cite{replica} with SAM2~\cite{SAM2} pseudo-labels. Bold denotes
    the default setting used in the main paper.}
    \label{tab:supp:ortho_tau}
\end{table}

\begin{table}[t]
    \centering
    \small
    \setlength{\tabcolsep}{8pt}
    \renewcommand{\arraystretch}{1.1}
    \begin{tabular}{ccccc}
        \toprule
        $\lambda_{\text{ray}}$ & IoU & Acc & Precision & Recall \\
        \midrule
        0.1  & 38.34 & 67.52 & 35.48 & 41.75 \\
        0.5  & 38.38 & 67.61 & 39.51 & 41.87 \\
        \textbf{1.0} & \textbf{38.40} & \textbf{67.89} & \textbf{40.42} & \textbf{41.47} \\
        2.0  & 38.37 & 67.86 & 42.62 & 42.27 \\
        \bottomrule
    \end{tabular}
    \caption{Sensitivity to $\lambda_{\text{ray}}$ on Replica~\cite{replica}
    with SAM2~\cite{SAM2} pseudo-labels. Bold denotes the default setting used
    in the main paper.}
    \label{tab:supp:lambda_ray}
\end{table}

We analyze the sensitivity of key hyperparameters: the orthogonality loss
weight $\lambda_{\text{ortho}}$, the cosine-similarity threshold $\tau$, and
the ray consistency loss weight $\lambda_{\text{ray}}$.
All experiments are conducted on the Replica~\cite{replica} dataset using
SAM2~\cite{SAM2} pseudo-labels, with the remaining hyperparameters fixed to
their default values.

These hyperparameters primarily control the stability of discrete group
assignments and mitigate group mixing under $\alpha$-blending.
Across our experiments, stronger regularization is associated with fewer fragmented predictions
with inconsistent IDs. This naturally decreases the
total number of predicted masks and helps unified segments surpass the
$\mathrm{IoU}{>}0.5$ threshold, thereby boosting both Precision and Recall.
Concurrently, the mean IoU may experience a marginal decrease because strict
feature quantization and ray constraints can occasionally induce minor
boundary smoothing on perfectly matched parts.

As shown in Table~\ref{tab:supp:ortho_tau}, performance remains stable across
a wide range of $\lambda_{\text{ortho}}$ and $\tau$ values.
Varying $\lambda_{\text{ortho}}$ from $0.1$ to $1.0$ yields less than $0.1$
IoU variation, while Precision gradually increases, reflecting the improved
grouping.
Similarly, $\tau$ shows minimal sensitivity, with IoU fluctuating within $0.2$
across all tested values.
For $\lambda_{\text{ray}}$ (Table~\ref{tab:supp:lambda_ray}), IoU and Accuracy
remain highly consistent. Meanwhile, Precision steadily improves as
$\lambda_{\text{ray}}$ increases, corroborating our observation that ray-level
regularization is consistent with reduced over-segmentation.
Overall, performance remains stable within the tested ranges, and the default
values used in the main paper are not the result of sensitive tuning.

\section{Pseudo-Label Quality Analysis}
\label{sec:supp:pseudolabel}

We compare the pseudo-labels generated by SAM2~\cite{SAM2} and DEVA~\cite{DEVA} on the eight Replica~\cite{replica} scenes shared by both methods and the ground truth. We report IoU, IDs per GT Instance, and Track Purity to measure per-view mask quality, cross-view fragmentation, and track-level identity consistency, respectively. Ground truth is used only for evaluation, and the following definitions are given for one scene with $T$ evaluation frames.

Let $M_{t,g}$ and $\widehat{M}_{t,h}$ denote the ground-truth mask of instance $g$ and the predicted mask of track $h$ in frame $t$, respectively. Here, $|\cdot|$ denotes the number of foreground pixels.

\paragraph{IDs per GT Instance.} IDs per GT Instance measures how many predicted track IDs represent one ground-truth object over the sequence. We first accumulate the pixel overlap between predicted track $h$ and ground-truth instance $g$:

\begin{gather}
    \label{eq:supp:pseudo_track_overlap}
    O_{h,g}
    =
    \sum_{t=1}^{T}
    \left|
        \widehat{M}_{t,h}
        \cap
        M_{t,g}
    \right|.
\end{gather}

Each predicted track is assigned to the ground-truth instance with which it has the largest accumulated overlap:

\begin{gather}
    \label{eq:supp:pseudo_track_assignment}
    g^\star(h)
    =
    \underset{g\in\mathcal{I}^{\mathrm{gt}}}{\arg\max}
    \;
    O_{h,g}.
\end{gather}

Let $\mathcal{S}_g=\{h\in\mathcal{I}^{\mathrm{pred}}\mid g^\star(h)=g\}$ denote the set of predicted tracks assigned to ground-truth instance $g$. We compute

\begin{gather}
    \label{eq:supp:pseudo_ids_per_gt}
    \mathrm{IDsPerGT}
    =
    \frac{1}{|\mathcal{I}^{\mathrm{gt}}|}
    \sum_{g\in\mathcal{I}^{\mathrm{gt}}}
    \max
    \left(
        1,
        |\mathcal{S}_g|
    \right),
\end{gather}

where $\mathcal{I}^{\mathrm{gt}}$ and $\mathcal{I}^{\mathrm{pred}}$ are the sets of sequence-global ground-truth and predicted IDs, respectively. The maximum with $1$ prevents a missed ground-truth instance from incorrectly lowering the average. A lower value indicates that each object is represented by fewer predicted IDs.

\paragraph{Track Purity.} Track Purity measures whether each predicted track mainly corresponds to one ground-truth object. Let $B_h$ denote the total foreground area of predicted track $h$, and let $B$ denote the total foreground area of all predicted tracks:

\begin{gather}
    \label{eq:supp:pseudo_track_area}
    B_h
    =
    \sum_{t=1}^{T}
    \left|
        \widehat{M}_{t,h}
    \right|,
    \qquad
    B
    =
    \sum_{h\in\mathcal{I}^{\mathrm{pred}}}
    B_h.
\end{gather}

Track Purity is then computed as

\begin{gather}
    \label{eq:supp:pseudo_track_purity}
    \mathrm{TrackPurity}
    =
    \frac{1}{B}
    \sum_{h\in\mathcal{I}^{\mathrm{pred}}}
    \max_{g\in\mathcal{I}^{\mathrm{gt}}}
    O_{h,g}.
\end{gather}

The numerator counts the pixels belonging to the dominant ground-truth instance of each predicted track, while $B$ is the total number of predicted foreground pixels. A higher value indicates less ID mixing within each track.

\begin{table}[t]
\centering
\small
\setlength{\tabcolsep}{6pt}
\renewcommand{\arraystretch}{1.1}
\begin{tabular}{lccc}
\toprule
Pseudo-label
& IoU $\uparrow$
& IDs / GT $\downarrow$
& Track Purity $\uparrow$ \\
\midrule
DEVA
& 0.1904
& 2.7891
& 0.7698 \\
SAM2
& 0.2058
& 3.1172
& 0.8303 \\
\bottomrule
\end{tabular}
\caption{Pseudo-label quality on Replica~\cite{replica}, shared by SAM2, DEVA, and the ground truth. Higher is better for IoU and Track Purity, whereas lower is better for IDs/GT.}
\label{tab:supp:pseudolabel}
\end{table}

\paragraph{Results.} As shown in Table~\ref{tab:supp:pseudolabel}, both pseudo-label sources remain imperfect compared with the ground truth. They exhibit errors in per-view mask quality, cross-view fragmentation where one object is represented by multiple track IDs, and track-level identity mixing. These results characterize the imperfect pseudo-label supervision used in our main experiments.

\section{Multi-Surface Rays}
\label{sec:supp:multisurface}

A camera ray may intersect multiple objects. However, as defined in \cref{eq2}, each Gaussian contribution is attenuated by front-to-back alpha blending. We denote the effective blending weight of the $i$-th Gaussian by $w_i(\bm{u})=\alpha_i\prod_{j=1}^{i-1}(1-\alpha_j)$. Consider two dominant Gaussian contributions with unit-normalized quantized features $\overline{\bm{q}}_1$ and $\overline{\bm{q}}_2$. Ignoring the small numerical-stability term $\epsilon$, we have

\begin{gather}
    \label{eq:supp:multi_surface_ray}
    \begin{aligned}
        \overline{\bm{Q}}(\bm{u})
        &=
        w_1\overline{\bm{q}}_1
        +
        w_2\overline{\bm{q}}_2,
        \qquad
        A(\bm{u})=w_1+w_2, \\
        \left(
            \frac{
                \left\|
                    \overline{\bm{Q}}(\bm{u})
                \right\|_2
            }{
                A(\bm{u})
            }
        \right)^2
        &=
        1-
        \frac{
            2w_1w_2
            \left(
                1-
                \left\langle
                    \overline{\bm{q}}_1,
                    \overline{\bm{q}}_2
                \right\rangle
            \right)
        }{
            \left(w_1+w_2\right)^2
        }.
    \end{aligned}
\end{gather}

When the front surface is opaque, the transmittance to the rear surface becomes small. For example, for two depth-ordered contributions, $w_2=\alpha_2(1-\alpha_1)$ approaches zero as $\alpha_1$ approaches one. Consequently, the rear object has little effect on the rendered feature norm and the ray consistency loss mainly regularizes Gaussians that visibly contribute to the pixel.

When two distinct surfaces have comparable blending weights, as may occur for transparent or translucent objects and uncertain depth boundaries, the rendered feature reflects contributions from multiple layers. In such cases, the interpretation of the normalized feature norm as single-surface group consistency becomes less direct. An explicit layer-aware formulation could further extend the method to account for multiple surface contributions.

\section{Applications}
\label{sec:supp:application}

\begin{figure}[t]
    \centering
    \includegraphics[width=\columnwidth]{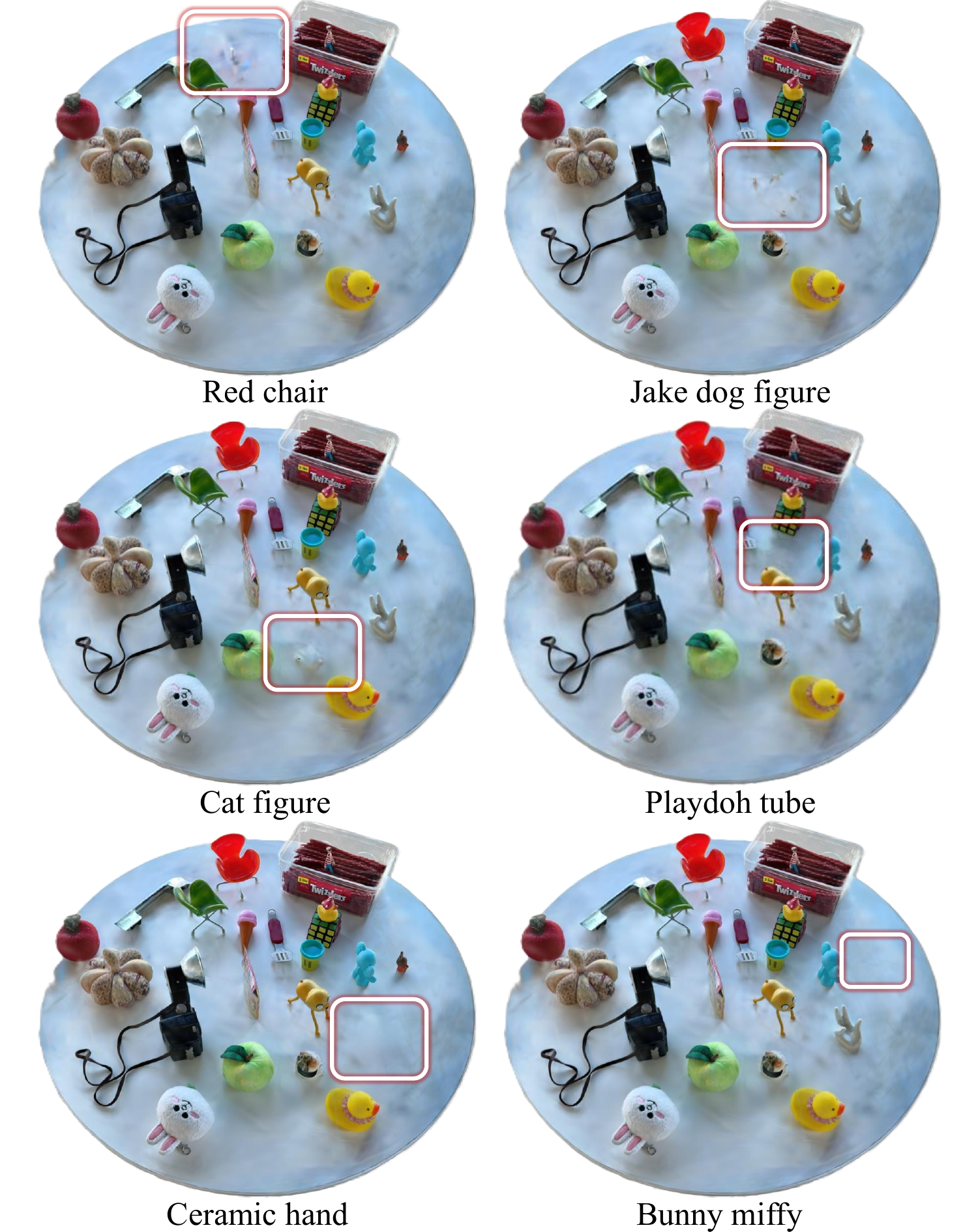}
    \caption{Instance-level object removal on the \textit{figurines} scene. Each target is removed by selecting a single predicted group ID and re-rendering the remaining Gaussians.}
    \label{supple:fig:application}
\end{figure}
We demonstrate a simple downstream application of the predicted 3D groups through instance-level object removal on the \textit{figurines} scene. Given a target group ID, we remove all Gaussians assigned to the group and re-render the remaining scene. Since the selection is defined directly on the Gaussian primitives, the edited representation does not require a separate 2D mask for each rendered view.

As shown in \cref{supple:fig:application}, each target object is removed by selecting a single predicted group ID. No additional clustering or post-processing is applied. This example illustrates that the learned groups can serve as direct selection units for Gaussian-level scene editing.

\section{Additional Qualitative Results}
\label{sec:supp:qualitative}

\begin{figure*}[t]
    \centering
    \includegraphics[width=0.92\textwidth]{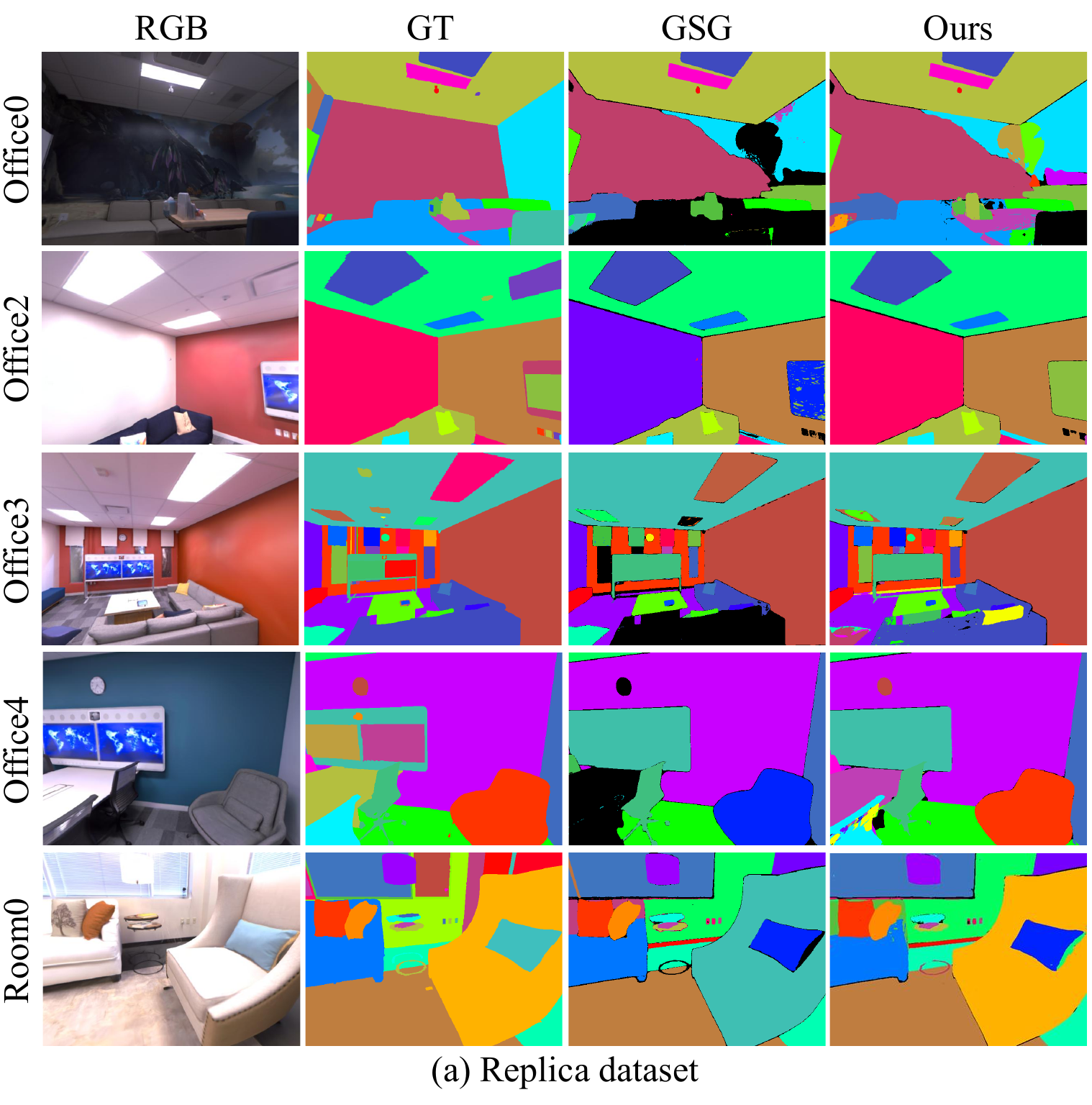}
    \caption{Qualitative results on the Replica dataset.}
    \label{fig:supp:replica}
\end{figure*}

\begin{figure*}[t]
    \centering
    \includegraphics[width=0.92\textwidth]{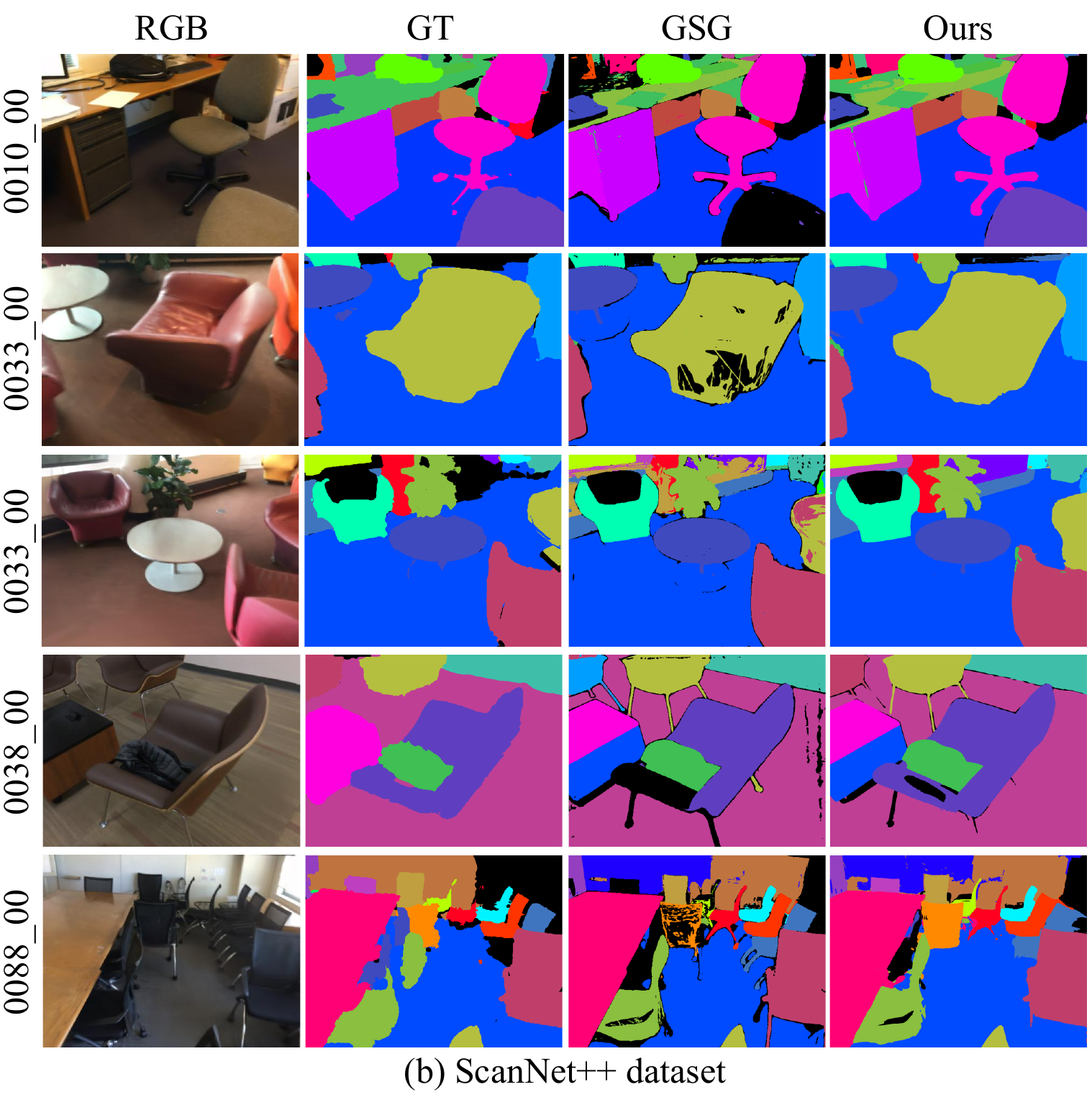}
    \caption{Qualitative results on the ScanNet++ dataset.}
    \label{fig:supp:scannet}
\end{figure*}

We provide additional class-agnostic instance-level segmentation results on Replica and ScanNet++ under the SAM2 pseudo-label setting. \Cref{fig:supp:replica,fig:supp:scannet} compare GSG and Group-Splat with the corresponding RGB images and ground truth. In the shown examples, GSG often divides one object into multiple regions or produces small spurious segments, whereas Group-Splat produces more spatially coherent instance predictions. These results complement the quantitative comparison in \cref{table:panoptic} and extend the qualitative evaluation beyond the three LERF-Mask scenes.

\section{Limitations and Future Work}
\label{sec:supp:limitation}

As with other methods that rely on 2D pseudo-labels, the segmentation quality of Group-Splat remains dependent on the reliability of the input masks. Our noise-robust objective reduces the influence of inconsistent instance IDs, but it does not explicitly refine inaccurate mask boundaries or recover object regions that are consistently missing from the pseudo-labels. Therefore, improving the spatial quality and cross-view consistency of the pseudo-labels remains a complementary direction for further improvement.
The ray consistency loss has the clearest interpretation when a single opaque surface dominates each rendered pixel. For transparent or translucent objects and uncertain depth boundaries, multiple surfaces may contribute comparable weights through $\alpha$-blending, resulting in a rendered feature that reflects multiple layers. Extending the current formulation with an explicit layer-aware representation could further broaden its applicability to such scenes.

\end{document}